\documentclass[11pt,a4paper]{article}

\usepackage[a4paper,margin=2.5cm]{geometry}
\usepackage{graphicx}
\usepackage{booktabs}
\usepackage{array}
\usepackage{amssymb,bm,mathrsfs,amscd}
\usepackage[tbtags]{amsmath}
\usepackage{multirow}
\usepackage{textcomp}
\usepackage{float}
\usepackage{capt-of}
\usepackage{flafter}
\usepackage{placeins}
\usepackage[numbers,sort&compress]{natbib}
\usepackage{tikz}
\usetikzlibrary{arrows.meta,positioning,calc,shapes.geometric}
\usepackage[colorlinks=true,citecolor=blue,linkcolor=blue,urlcolor=blue]{hyperref}
\newcommand{\orcidicon}[1]{%
  \href{https://orcid.org/#1}{%
    \hspace*{0.5em}\raisebox{-0.45ex}{\includegraphics[width=0.8em]{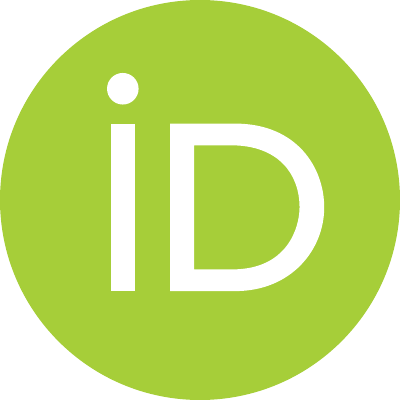}}%
  }%
}

\title{A Goal-Driven Agentic AI Framework for Autonomous \\ Partial Wave Analysis}

\author{
Benhou Xiang$^{1,2,}$\thanks{xiangbh@ihep.ac.cn}\orcidicon{0009-0001-6156-1931}\hspace{0.55em}
Shuangshi Fang$^{1,2,3,}$\thanks{fangss@ihep.ac.cn}\orcidicon{0000-0001-5731-4113}\hspace{0.55em}
Beijiang Liu$^{1,2,}$\thanks{liubj@ihep.ac.cn}\orcidicon{0000-0001-9664-5230}\\[6pt]
\small
$^{1}$Institute of High Energy Physics, Chinese Academy of Sciences, Beijing 100049, China\\
$^{2}$University of Chinese Academy of Sciences, Beijing 100049, China\\
$^{3}$School of Physics, Henan Normal University, Xinxiang 453007, China
}
\date{}

\begin{document}

\maketitle

\begin{abstract}

Partial wave analysis (PWA) is an essential tool in the study of hadron spectroscopy, enabling determinations of  the quantum
numbers, masses, widths, and couplings of hadron states by fitting coherent amplitude
models to data. 
With increasing data statistics and model complexity, PWA becomes time-consuming and computationally demanding, posing a major challenge for conventional expert-driven analyses.
We present \texttt{Auto-PWA}, a goal-driven
agentic AI framework in which a large language model (LLM) autonomously performs PWA through an iterative loop of model selection, fitting, and physics validation. A
deterministic gate enforces the symmetries and conservation laws for each proposed
model and supplies guidance from a knowledge base, while a persistent memory
maintains the analysis status across successive rounds. In three blind
truth level channels of increasing complexity, \texttt{Auto-PWA} reconstructs the correct
partial wave models from an empty configuration without human intervention. A controlled comparison shows that both the knowledge base guidance and the memory contribute to reliable autonomous model selection.
\texttt{Auto-PWA} thus bridges the capability gap between a general-purpose LLM and
the specialised task of PWA, providing an approach to accelerating data analyses.

\end{abstract}

\section{Introduction}
\label{intro}
Hadron spectroscopy is essential for understanding how quarks and gluons form bound states through the strong interactions, which lies at the core of hadron physics.
In particular, the search for
exotic hadrons beyond the quark model is of great importance for understanding the
strong interaction~\cite{Gross:2022qcd}. Because of color confinement, quarks are
bound inside hadrons at the Fermi scale and can never be observed in isolation.
Hadron states have extremely short lifetimes, so their search and study must
proceed through the analysis of the multidimensional distributions of final state
particles produced in high energy reactions. Partial wave analysis (PWA) is a key method for this purpose. By fitting coherent amplitude models to the data, it extracts essential information about hadronic resonances, including their masses, widths, spin–parity quantum numbers, and coupling strengths.

A PWA performs a multidimensional fit to massive data sets. The fit model is
composed of complex amplitudes that describe the various physical processes
contributing to the reaction. PWA therefore involves an enormous combinatorial search space. Analysts must use repeated fits to statistically test a wide range of possible intermediate resonances and physical processes, while determining the relevant parameters of the corresponding amplitudes. For this
reason, under the traditional manual mode of research, a PWA typically takes
months.

Recent developments in the \texttt{CTPWA}~\cite{Xiang:2026nwt} fitting framework have significantly accelerated the computational aspects of PWA. However, the iterative process of proposing, testing, and refining models remains largely manual and continues to be the primary bottleneck.
Large language models
(LLMs) exhibit strong reasoning and planning ability~\cite{Yao:2023react}, and
autonomous research with LLMs has been demonstrated in chemistry and particle
physics~\cite{Boiko:2023coscientist, He:2026jjb}. PWA, however, is one of the most demanding applications for such agents. Its amplitude models must satisfy exact conservation laws, its search space grows combinatorially, and its execution depends on dozens of interrelated decisions. Moreover, every model modification requires statistical validation. These challenges cannot be addressed by a general-purpose LLM through prompting alone.

We therefore developed \texttt{Auto-PWA}, the first agentic AI framework for
autonomous PWA. 
Rather than asking an LLM to perform the entire analysis in a single pass, Auto-PWA organizes the scientific challenges into a goal-driven loop of deciding, gating, fitting, and evaluating. 
 The LLM acts as the decision-making agent, guided by two engineered components: a gate that deterministically checks each proposal against the physics constraints in Section~\ref{sec:constraints} and injects domain knowledge at the point of decision; and a persistent memory that tracks the evolving analysis state, allowing the process to resume after interruptions and across context limits.
Section~\ref{sec:requirements} introduces the  scientific challenges for the current PWA. Section~\ref{sec:loop}
describes the framework of \texttt{Auto-PWA}. Sections~\ref{sec:constraints} and~\ref{memory} detail the gate and persistent memory, respectively, in \texttt{Auto-PWA}. Section~\ref{demo} presents blind tests and controlled comparisons, while Section~\ref{summary} summarizes the framework and outlines future directions.

\section{Scientific challenges of CTPWA}
\label{sec:requirements}

Formally, a PWA models the multidimensional intensity distribution of a reaction as
a coherent sum of decay chains,
\begin{equation}
\mathcal{M}(\Phi) = \sum_{c}\, a_{c}\,\mathcal{A}_{c}(\Phi),
\qquad
I(\Phi) = \left|\mathcal{M}(\Phi)\right|^{2},
\label{eq:amp}
\end{equation}
where each chain $c$ is specified by a partition of the final states, a
sequence of intermediate resonances with definite spin-parity $J^{P}$ and line
shape, and orbital-spin couplings at every vertex, while $\Phi$ denotes the
phase space coordinates. 
Although the current \texttt{CTPWA} framework has significantly reduced the computational time, PWA remains a complex, multidimensional analysis involving many parameters. Any automated system must therefore address four scientific challenges.

\emph{Enforcing exact conservation laws} 
Every candidate decay chain must
satisfy the applicable conservation laws and symmetry requirements.
Angular-momentum coupling constrains the allowed $J^{P}$ quantum numbers at
the production and decay vertices; charge-conjugation parity must be
conserved where applicable; identical-particle symmetry constrains the
amplitude under particle exchange; and energy-momentum conservation
determines whether a channel is kinematically accessible. A model that
violates any of these requirements is physically inadmissible, regardless
of its fit quality. These are the constraints that can be checked unambiguously for each proposed model.

\emph{Searching a combinatorial model space.} The number of candidate models grows combinatorially with the number of particles in the final state: each partition can give rise to multiple topologies, each topology can accommodate multiple resonances, and each
resonance can contribute through several allowed partial waves. An exhaustive search is therefore infeasible, and the analysis must proceed through a sequence of informed, evidence-driven decisions, each testing one or more proposed changes to the model.

\emph{Assessing statistical adequacy.} Model selection is empirical: 
a proposed change is accepted only if the improvement in fit quality
is statistically significant, and the final model must provide a good
description of the data across phase-space projections. A controlled
iterative analysis therefore requires a stable baseline, reliable fit
results, and an explicit record of the candidates tested and the
corresponding decisions.

\emph{Maintaining a long-horizon analysis.} 
A realistic analysis involves
hundreds of interdependent rounds, with each decision informed by the outcomes
of previous rounds. Decision-relevant information, including the baseline
configuration, a record of tested and rejected candidates, and pending
hypotheses, must be preserved accurately and remain available throughout
the analysis. Otherwise, the process may drift, revisit rejected candidates, or lose track of hypotheses.

A general-purpose LLM, however capable, can not meet these challenges by
itself. First, its parametric knowledge does not guarantee physical validity.
For example, it may confidently propose a state or interaction vertex that
violates a conservation law, but confidence alone does not establish
physical validity. Second, its context
window is finite: a long analysis quickly exceeds any fixed window, and even
nominally long-context models do not use their full window
reliably~\cite{Liu:2024lost,Hsieh:2024ruler}. Third, an LLM has no persistent external record by default. Without one, it
cannot reliably track the current baseline and may repeat rejected
attempts, lose pending hypotheses, or drift from the actual analysis
status. Finally, an unconstrained LLM may terminate prematurely: finding
no significant residual structure within a restricted model, it may
declare convergence even though other topologies remain unexplored.

\section{\texttt{Auto-PWA Framework}}
\label{sec:loop}

To address the above challenges, \texttt{Auto-PWA} decomposes the physics analysis into an engineered
loop rather than delegating the whole analysis to the LLM in a single pass. The
fitting engine \texttt{CTPWA} is wrapped as an engineering layer, and the analysis
is treated as a sequence of decisions about the amplitude model. The layer defines the protocol under which the agent, the analyst, and the fitter act on the same recorded status, and the unit of work is the \emph{round}: one or more proposed model changes are evaluated by
the same engine, assessed according to the same criteria, and recorded in the same ledger. Then the loop addresses the four challenges as follows. A deterministic gate
enforces the exact conservation laws and cannot be bypassed by the LLM. The decision step manages the combinatorial search by proposing one or more candidate changes in each round, guided by injected domain
knowledge. The evaluation step assesses statistical adequacy, accepting
a change only when the improvement in fit quality exceeds statistical
fluctuations. Finally, persistent memory supports long-running analyses
by storing the analysis state outside the LLM.

\begin{figure}[htbp]
\centering
\includegraphics[width=0.91\textwidth]{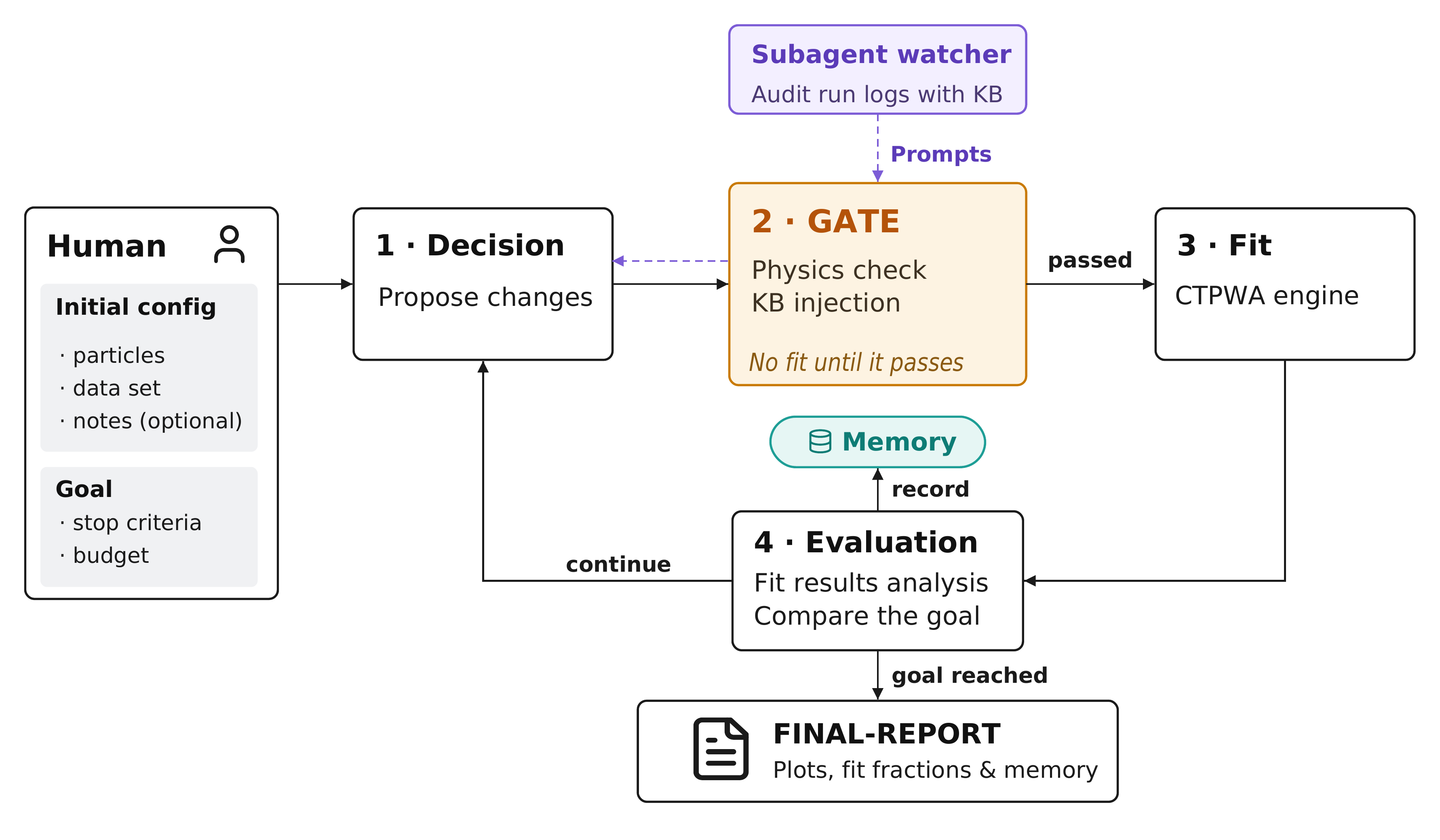}
\caption{The framework of Auto-PWA. The analyst specifies the initial configuration and the goal.
In each round, the agent proposes candidate changes, while
 the gate checks against the physics rules and injects knowledge base (KB)  before
any fit is submitted. The candidate fits are performed by minimizing the negative log-likelihood (NLL), and the evaluation step
compares the results with the goal. The loop continues until the goal is reached. The watcher subagent reviews the run logs and injects prompts at the gate, where the agent must assess its
applicability.}
\label{fig:loop}
\end{figure}

The analyst provides an initial configuration and a goal, which specifies a
stopping condition and the round budget. The loop then runs
autonomously, as shown in Fig.~\ref{fig:loop}. In each round, the agent reads the
configuration, goal, and record, and proposes one or more candidate changes together
with their expected effects. A round may involve several candidate fits. For example,
when a mass region contains several resonances, the agent can test different resonance assignments within the same round. Each proposal must pass through the gate before any fit is
submitted. The gate checks the proposal against the physics rules and attaches relevant guidance from the
knowledge base (Section~\ref{sec:constraints}) selected by a watcher
subagent (Section~\ref{sec:experience}). Each  proposal that passes the gate is fitted and
recorded in the ledger (Section~\ref{memory}). The evaluation step then assesses the fit
results. A proposed change is retained only if it improves the fit beyond statistical fluctuation;
otherwise the round returns to the baseline. The  evaluation also compares the fit
with the goal. If the goal condition is met, the loop ends; otherwise another round
begins, subject to the specified round budget. For example, a goal
may require every projected distribution to satisfy $\chi^2/\mathrm{ndf}<2$ and
$\max|\mathrm{pull}|<5$, and require the NLL to show no statistically significant further improvement. 
The analyst can inspect the record or interrupt the loop at any time, and can also submit a proposal for consideration in the next round under the same procedure.

Evaluation remains the least developed component of the loop. Its  criteria depend on the
goal, and  a genuine
multidimensional goodness-of-fit assessment remains an open problem because the amplitude model is judged on projections of phase space. Classifier-based tests
that localise the  discrepancies between data and model predictions have been proposed~\cite{Hou:2026gof}. Such tests can be incorporated into the loop without changing its structure, since the loop is  independent of the specific evaluation method. 

In general, \texttt{Auto-PWA} is implemented as a plugin on the DeepSeek Harness runtime~\cite{dsh} and has two groups of tools: physics tools and workflow tools. 
 The physics tools check the fundamental symmetries and
constraints of a proposed decay, including allowed $J^{PC}$ quantum
numbers at the production and decay vertices, kinematic thresholds, and
identical-particle symmetry. They also provide access to the PDG
table~\cite{ParticleDataGroup:2026mpi} and a local registry of states,
to ensure that each resonance has a documented source, such as a PDG
average or a literature reference. The workflow tools submit and monitor fits, evaluate results, and maintain the ledger, digest, and round records, which also allows an interrupted analysis to be resumed.

\section{Physics Constraints and Knowledge Base Guidance}
\label{sec:constraints}

Every model submitted to the fitting engine must be physically valid, and the search
must be guided by experience rather than blind enumeration. 
Both requirements meet at
the gate. As a mandatory
checkpoint, it evaluates every proposal before a fit is submitted, which enforces the exact physics rules deterministically, making the
physical admissibility of submitted models independent of the LLM's reliability, and inject domain knowledge at the decision point to guide the next proposal. 
The checks are mandatory, whereas the guidance is advisory. This separation allows the gate to enforce physical constraints while
preserving the agent's flexibility in exploring the model space.

\subsection{Physical Constraints and Model Validation}
\label{sec:physical}

LLMs can propose plausible states, partial waves, and topologies, but, as discussed in
Section~\ref{system}, confidence does not establish physical validity. The gate
translates the physics requirements into executable checks: a fit is submitted only if the
proposed amplitude model satisfies a set of deterministic predicates.
Physical constraints are thus enforced
by the workflow rather than left to the LLM's judgment.

The object on which these constraints act is a PWA model, a coherent sum of decay
chains as in Eq.~(\ref{eq:amp}). For each intermediate resonance, the $J^{P}$
determines the vertex tensors and the allowed orbital-spin combinations, while its
line shape enters the propagator.
The complex couplings and the numerical fit are determined by the fitting
engine~\cite{Zou:2002ar,Jing:2023rwz,Jing:2024mag}. \texttt{Auto-PWA} edits the
model content, including topologies,
partial waves, resonances, line shapesand parameter policies, but does not replace that engine.

The gate checks the \texttt{CTPWA} configuration from which the fitting engine constructs the amplitude model. It verifies that the proposed decay satisfies the fundamental
symmetries and conservation laws, including the allowed $J^{P}$ at the
production and decay vertices, $C$ parity, identical-particle symmetry, and
energy-momentum conservation. It also checks the PDG identity of the particles and
that the configuration file is complete, correctly formatted, and internally
consistent, including parameter ranges. These checks are implemented
as deterministic predicates and can be extended without modifying the loop or the
agent. The gate revalidates the complete configuration regardless of whether it
was generated by the agent, by a script, or the analysts.
Any configuration that fails a check is
blocked from reaching the fitting engine. The gate thus guarantees that no model violating these rules
reaches the fitter. Whether the model describes the data well, by contrast, is a
statistical question addressed by the fit results. The separation distinguishes the 
enforcement of  physical constraints from the evaluation of statistical adequacy.

\subsection{Knowledge Base Guidance at the Gate}
\label{sec:experience}

Not all useful  of knowledge could be expressed as a decidable constraint.  The distinction
from the checks in Section~\ref{sec:physical} is one of authority rather than subject matter. The checks
are mandatory and a violation blocks the fit, whereas the knowledge base is
advisory. A card can shape a decision, but it cannot edit a configuration, override
a gate, or declare an amplitude model valid. It could also record an analysis heuristic, a
model-specific failure mode, or a physics fact that is not conveniently encoded as
a universal predicate, for example process-dependent partial wave conventions. Such
knowledge is retrieved only when its conditions match the current decision; this
conditional retrieval also keeps each injected prompt short. A rule that becomes
stable and decidable can subsequently be  incorporated into the gate.

\texttt{Auto-PWA} stores such knowledge in short notes (cards) and longer guides
(playbooks). Each entry with explicit applicability conditions, evidence, and scope, in which the 
Group-level entry preserves reusable lessons, whereas the analysis-level entry is specific  for a single analysis. Three examples are:
\begin{itemize}
\item \emph{Antibaryon parity.} The intrinsic parity of an antibaryon is opposite
to that of the corresponding baryon.
\item \emph{Topology coverage in multi-body decays.} A search for a multi-body decay begins by tabulating
the first-level partitions, including the $2+2$ and $1+3$ forms for a
four-body decay. Each candidate decay chain is recorded as included or excluded, together with the reason for that decision, which helps
prevent an incomplete model from being mistaken for a completed one.
\item \emph{Meson decays to baryon-antibaryon pairs.} A meson can decay into a
baryon--antibaryon pair when phase space allows. For example,
$J/\psi\to p\bar{p}$ is allowed.
\end{itemize}

These above guides apply only under specified conditions and do not introduce
additional conservation laws. Any resulting proposal must still pass the
gate, and its fit must be evaluated against the analysis goal.

A watcher subagent examines the main LLM's run log, the current analysis status, and
the proposed change and its expected effect in light of the knowledge base. It then
nominates at most one relevant card for consideration at the next gate. 
At the gate, the nominated card is presented
together with the validation result, and the agent must decide whether the guidence applies. In this case, unlike a card merely placed in the context or retrieved in a
separate step, the gate prompt requires an explicit response before the
fit can proceed.
Before the fit submission, the agent must record whether it accepts or rejects the card's guidance and explain its decision. Disagreement is permitted, but the guidance
cannot be silently skipped.
This mandatory response makes the gate the reliable point of
contact: the LLM is
already reasoning about the proposed fit and must respond before proceeding.
The
agent may also query the knowledge base directly, but the workflow does not depend
on it doing so.

The knowledge base remains advisory throughout. A prompt cannot edit a
configuration, launch a fit, override a gate, or decide whether a partial wave is
accepted. Each injection is recorded together with its
trigger, the card's content, and the agent's response, allowing its
influence to be audited. Together, the mandatory
checks and the auditable advisory layer support physical correctness: what is
exact is enforced deterministically, and what is heuristic is presented, judged,
and recorded rather than trusted blindly.

\section{Memory for long-horizon analysis}
\label{memory}

A long-horizon analysis must keep its decision-relevant information accurately and
make it available across many of dependent rounds. 
Each round of a PWA analysis produces a configuration, fit results,
diagnostics, and a decision. After many rounds,
the conversation that
contains this information becomes dominated by intermediate details, even
though only a small subset of facts is needed for the next decision:
which model defines the baseline, which resonances have been tested or
rejected, and which hypotheses remain pending. Providing the
complete history increases the context cost and dilutes the evidence that
matters~\cite{Liu:2024lost,Hsieh:2024ruler}. A larger context window only postpones the
problem; it does not resolve the mismatch between a compact current status and an expanding record.  A
loop that reconstructs its analysis state from the conversation may therefore drift. The baseline, the list of tested resonances,
and the pending hypotheses are only as reliable as the LLM's summary of
its own history, and that reliability cannot be assumed to remain
constant as the analysis grows.

The memory serves three purposes in long-horizon analyses: it limits the context as rounds accumulate, reconstructs the current analysis state after
an interruption, and provides a decision-oriented summary without requiring the LLM to reread the complete history.

\begin{figure}[htbp]
\centering
\includegraphics[width=0.89\textwidth]{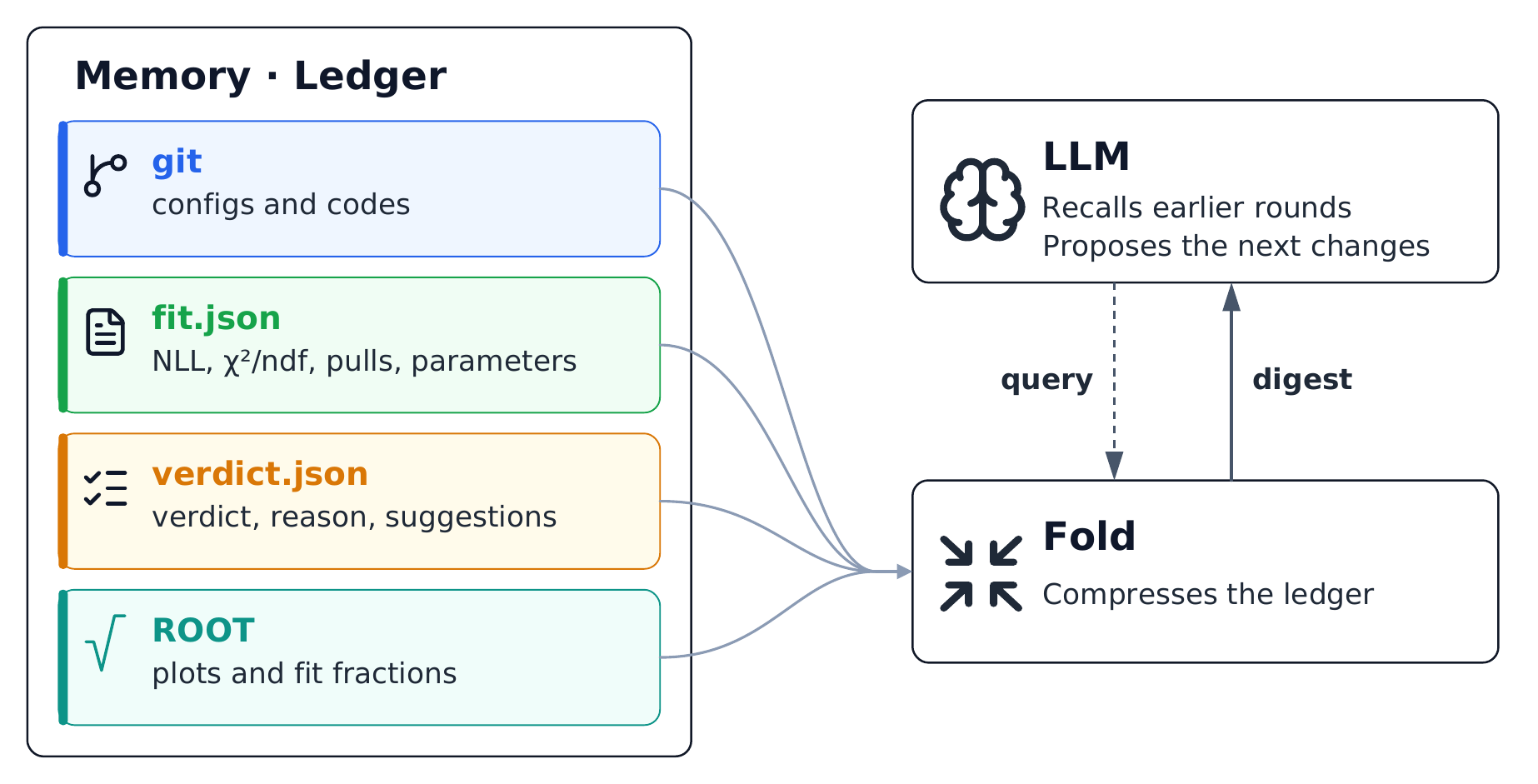}
\caption{Persistent memory in \texttt{Auto-PWA}. 
 For each round, the append-only ledger stores the
configuration (Git), fit results (\texttt{fit.json}), evaluation verdict
(\texttt{verdict.json}), and plots and fit fractions (ROOT files). A
deterministic fold summarizes the ledger in a bounded digest. The agent reads this digest and can query the fold for additional information when recalling earlier rounds and
proposing subsequent model changes.}
\label{fig:memory}
\end{figure}

The memory separates the recorded evidence from the derived analysis status as shown in Fig.~\ref{fig:memory}. The
ledger is append-only and records, for each round, a snap shot of the configuration, the fit results, the evaluation verdict, and a reference to the code version. A deterministic folding tool derives the current analysis status from the ledger alone. Because it does not call  the LLM,  the same evidence always yields the same status. The fold then
identifies the current baseline, the candidates already tried or rejected, and the best NLL; it can also reconstruct the analysis status at any earlier round. Each invocation of the fold returns a bounded digest of that status, typically of order $10^{3}$ characters. This digest is also injected at the beginning of every round  and contains the baseline, the candidates already tried or rejected, and the pending
hypothesis. Earlier entries remain available on request. Because the ledger and its output files persist, an interrupted run can be resumed by reconstructing the analysis status from the recorded files rather than from the conversation. If the analysis
returns to an earlier model, that decision is appended as a new entry rather than deleting the existing history.
In this way, the memory, rather than the LLM, has the responsibility for the correctness
of the analysis status throughout the run.

\section{Benchmark Results and Controlled Comparison}
\label{demo}

\subsection{Toy Monte Carlo samples}

To evaluate the capability of \texttt{Auto-PWA}, we designed three realistic physics analyses of increasing difficulty, including
$J/\psi\to K^+K^-\eta$,
$\psi(2S)\to\gamma\chi_{c1}$ with $\chi_{c1}\to pK^-\bar\Lambda$, and
$J/\psi\to\eta'\pi^+\pi^-\pi^0$. For each analysis, the data sample is generated
from a truth amplitude using the \texttt{CTPWA} toy Monte Carlo (MC)  generator. Events are obtained by rejection sampling from
uniform phase space, without detector simulation or background, as
summarized in Table~\ref{tab:benchmark}. Therefore, the known truth amplitude provides a reference for offline comparisons.

The truth amplitude and the resonance list are withheld from the agent. It thus receives only the events, a phase-space file, and an otherwise empty configuration containing the particle and data-set information. After that the agent  iterates without human intervention, using the example stopping criteria in Section~\ref{system}.
Recovery of the truth model is assessed
only offline and does not enter the stopping criterion. 
All runs use $DeepSeek$ $V4.1$ $Flash$ with maximum reasoning effort.

\begin{table}[htbp]
\centering
\small
\setlength{\tabcolsep}{3pt}
\renewcommand{\arraystretch}{1.05}
\caption{Benchmark settings: injected resonances, grouped by subsystem and spin-parity $J^P$;
cascade parents are excluded.}
\label{tab:benchmark}
\makebox[\textwidth][c]{\begin{tabular}{@{}>{\raggedright\arraybackslash}p{0.21\textwidth}>{\raggedright\arraybackslash}p{0.15\textwidth}c>{\raggedright\arraybackslash}p{0.38\textwidth}@{}}
\toprule
Channel & Subsystem & $J^P$ & Intermediates \\
\midrule
\multirow{5}{0.21\textwidth}{\raggedright $J/\psi\to K^+K^-\eta$}
 & \multirow{2}{0.15\textwidth}{\raggedright $K^+K^-$} & $1^-$ & $\phi(1680)$, $\phi(2170)$ \\
 & & $3^-$ & $\phi_3(1850)$ \\
\cmidrule(lr){2-4}
 & \multirow{3}{0.15\textwidth}{\raggedright $K^\pm\eta$} & $1^-$ & $K^*(1410)^\pm$ \\
 & & $2^+$ & $K_2^*(1430)^\pm$ \\
 & & $4^+$ & $K_4^*(2045)^\pm$ \\
\midrule
\multirow{5}{0.21\textwidth}{\raggedright $\psi(2S)\to\gamma\chi_{c1}$, $\chi_{c1}\to pK^-\bar\Lambda$}
 & \multirow{2}{0.15\textwidth}{\raggedright $pK^-$} & $3/2^-$ & $\Lambda(1520)$ \\
 & & $1/2^-$ & $\Lambda(1670)$ \\
\cmidrule(lr){2-4}
 & \multirow{2}{0.15\textwidth}{\raggedright $K^-\bar\Lambda$} & $1/2^+$ & $\bar N(1650)$ \\
 & & $1/2^-$ & $\bar N(1710)$ \\
\cmidrule(lr){2-4}
 & $p\bar\Lambda$ & $2^-$ & $K_2(2250)$ \\
\midrule
\multirow{5}{0.21\textwidth}{\raggedright $J/\psi\to\eta'\pi^+\pi^-\pi^0$}
 & \multirow{2}{0.15\textwidth}{\raggedright $\eta'\pi$} & $0^+$ & $a_0(1450)$ \\
 & & $2^+$ & $a_2(1700)$ \\
\cmidrule(lr){2-4}
 & $\pi\pi$ & $1^-$ & $\rho(770)$ \\
\cmidrule(lr){2-4}
 & $\pi^+\pi^-\pi^0$ & $1^-$ & $\omega(1420)$, $\omega(1650)$ \\
\cmidrule(lr){2-4}
 & $\pi\pi\eta^\prime$ & $1^-$ & $\rho(1700)$ \\
\bottomrule
\end{tabular}}
\end{table}

\subsection{Autonomous Analysis Results}
\begin{figure}[ht]
\centering
\includegraphics[width=0.9\textwidth]{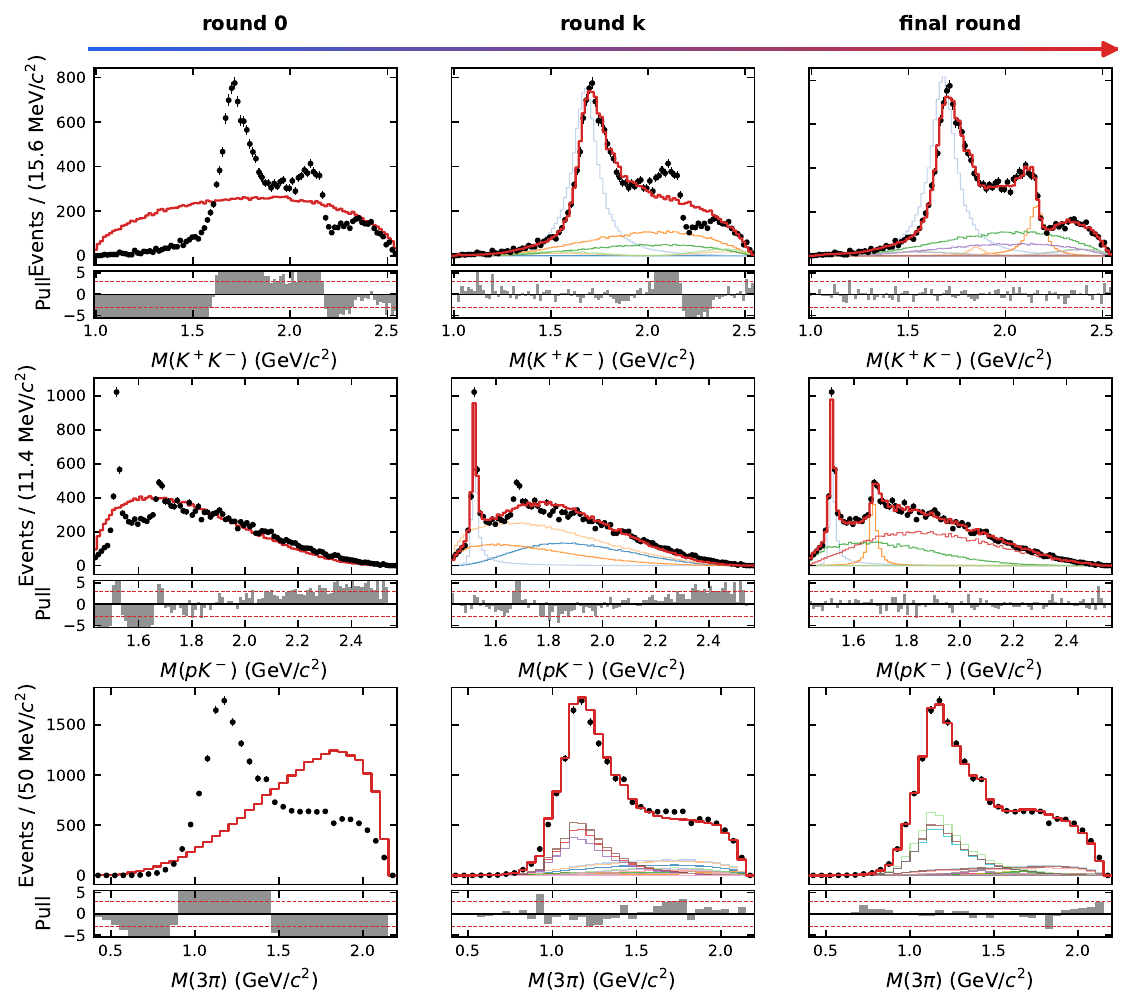}
\caption{ Fit evolution for the three channels, ordered by increasing complexity: $J/\psi\to K^+K^-\eta$; $\psi(2S)\to\gamma\chi_{c1}$ with
$\chi_{c1}\to pK^-\bar\Lambda$; and
$J/\psi\to\eta'\pi^+\pi^-\pi^0$. Each row corresponds to one channel, and the columns show the first, an intermediate, and the final round.
Thus, each row illustrates the improvement in the fit from left to right.
Each panel shows the data, the total fit, the partial-wave contributions, and the pull distribution.
}
\label{fig:p1iter}
\end{figure}

With the \texttt{Auto-PWA}, all three analyses complete autonomously. It was found that each of these them runs reaches the fit-quality stopping
condition and the final model contains every injected resonance. These results demonstrate that \texttt{Auto-PWA} can perform goal-driven partial wave analysis. Starting from an empty configuration and a specific goal, the
loop itself proposes, validates, fits, and evaluates
successive models until the stopping criterion is met, without human
intervention.
Figure~\ref{fig:p1iter} shows the fit at three stages of the analysis. The initial partial-wave model does not adequately describe the data (left). As the analysis proceeds, the model improves and achieves better agreement with the data (middle). By the end of the analysis, the NLL shows no statistically significant further improvement, and the model provides an adequate description of the data (right). 

\subsection{Study of Knowledge Guidance and Memory}

To verify whether the above excellent performance depends the knowledge base guidance and the memory
rather than to the LLM alone, we performed a controlled comparison in which both supports were removed. In this configuration, the LLM drove the loop without access to the knowledge base or persistent memory.
We refer to the full system as the full framework and to this configuration as the reduced framework.
The deterministic physics checks of the gate remained active in both frameworks. Because the two supports were removed simultaneously, this comparison does not isolate their individual contributions.
Nevertheless, the failure modes described below identify the mechanisms relevant to each analysis channel.

\begin{figure}[htbp]
\centering
\includegraphics[width=0.9\textwidth]{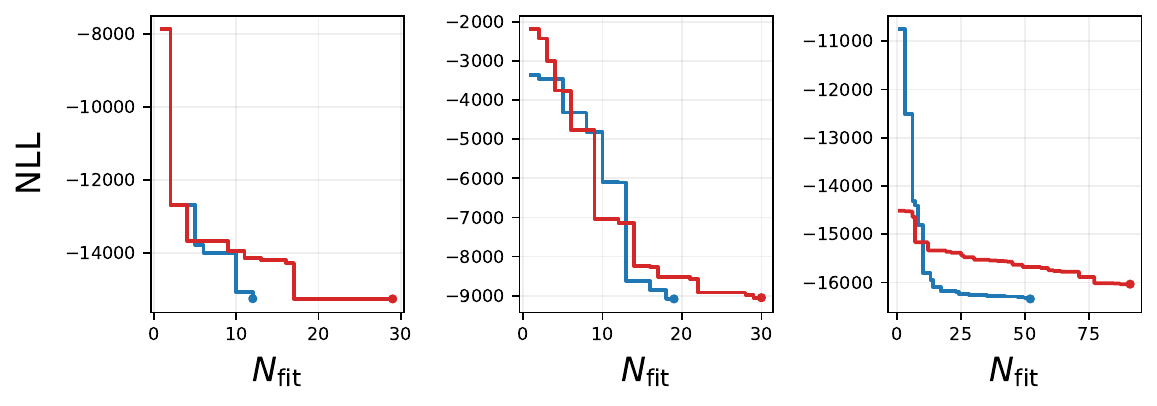}
\caption{Best-observed NLL as a function of the cumulative number of fits. Blue histograms show the full framework, and red histograms show the reduced
framework. From left to right, the panels correspond to the three channels in the order listed in Table~\ref{tab:benchmark}.}
\label{fig:bestsofar}
\end{figure}

Table~\ref{tab:effort} compares the number of fits and the final NLL obtained by the two
frameworks. Although the aggregate favours the full framework, the three channels exhibit distinct
behaviors, whose differences are physically instructive.
Figure~\ref{fig:bestsofar} shows the evolution of the best observed NLL as a function of the cumulative number of fits for the full and reduced frameworks.

For $J/\psi\to K^+K^-\eta$, both frameworks reach the stopping condition. The full framework requires only 12 fits, compared with 29 for the reduced framework, but achieves a slightly worse final NLL despite the shorter run. The remaining discrepancy is broad and is not associated with a missing topology or an incorrect parity assignment. This channel is therefore
less sensitive to the knowledge base and provides only limited evidence for the role of persistent memory.

For $\psi(2S)\to\gamma\chi_{c1}$ with $\chi_{c1}\to pK^-\bar\Lambda$, the full
framework correctly assigns the antibaryons
by adding $\bar N(1650)$ and $\bar N(1710)$ to 
describe the $K^-\bar\Lambda$ mass distribution. Without the guidance that an antibaryon has opposite intrinsic parity to its baryon counterpart, the reduced framework instead repeatedly tries $N(1650)$ and$N(1710)$. To address the resulting discrepancy, it  adds a $\bar\Delta(1620)$ from the literature.
Although the final NLL is close to that of the full framework,  
the resulting model is physically incorrect: the $\bar\Delta$ has $I=3/2$, whereas the $K^-\bar\Lambda$ system can only have $I=1/2$. 
In this case, the antibaryon-parity guidance presented at the gate helps the full framework avoid the misassignment. The result illustrates that statistical adequacy alone cannot exclude an unphysical model.

For $J/\psi\to\eta'\pi^+\pi^-\pi^0$, the most complex topology case, the four-body decay admits more than one first-level partition, including the $2+2$ and $1+3$ configurations,
each of which gives rise to distinct decay chains. The full framework ultimately identifies nine chains.
 By contrast, the reduced framework explores only six and never tests the remaining three.  
Its fit appears locally adequate, and, without an external record
of the unexplored topologies, the analysis does not progress toward the complete model. The reduced run was terminated by the analyst before the complete topology was reached; consequently, the fit-count comparison in this channel is not a like-for-like measure of convergence.
The topology guidance at the gate
is the relevant intervention in this case, while the persistent memory enables a systematic, nonrepeating search over the required number of rounds. This example shows how the two components work together to support correct long-horizon execution:the guidance directs attention to missing topologies, and the memory prevents the loop from drifting, repeating rejected attempts, or losing track of unexplored branches.

\begin{table}[htbp]
\centering
\small
\setlength{\tabcolsep}{5pt}
\renewcommand{\arraystretch}{0.98}
\caption{Number of fits in the full and reduced frameworks; slash-separated
values are reported in that order. The final two columns report the final NLL and
whether the fit-quality stopping condition was met.}
\label{tab:effort}
\begin{tabular}{@{}>{\raggedright\arraybackslash}p{0.31\textwidth}ccc@{}}
\toprule
Channel & $N_{\rm fit}$ & Final NLL & Goal met \\
\midrule
$J/\psi\to K^+K^-\eta$ & 12/29 & \mbox{$-15260.75/-15267.45$} & yes/yes \\
$\psi(2S)\to\gamma\chi_{c1}$, $\chi_{c1}\to pK^-\bar\Lambda$ & 19/30 & \mbox{$-9081.22/-9050.56$} & yes/yes \\
$J/\psi\to\eta'\pi^+\pi^-\pi^0$ & 52/91 & \mbox{$-16298.76/-16034.23$} & yes/no \\
\bottomrule
\end{tabular}
\end{table}

These benchmarks are truth-level and background-free, with one run per framework and one
LLM. The fit-count comparison therefore indicates a trend rather than establishes a scaling law. The \texttt{Auto-PWA} is intended to assist an analyst in which the knowledge-base guidance remains advisory, and a human proposal is recorded in the same ledger and considered in the next round.

\section{Summary}
\label{summary}

\texttt{Auto-PWA} is a goal-driven agentic AI framework for autonomous PWA.
Because PWA amplitude models are subject to exact conservation laws, the model space grows combinatorially, long-running analyses can exceed the available context window, and proposed model changes require statistical validation, the complexity and specialized nature of PWA make it difficult to delegate the analysis to a general-purpose LLM through prompting alone. 
\texttt{Auto-PWA} addresses these challenges through an engineered loop that uses \texttt{CTPWA} as the fitting engine. Two components support the loop. The gate ensures that every model entering the fitter satisfies the physics
rules described in Section~\ref{sec:constraints}, which is independent of the LLM's judgment, while the persistent memory 
maintains the analysis status across rounds, interruptions, and returns to earlier models, allowing the loop to operate over a long horizon.

In the three blind truth-level channels, \texttt{Auto-PWA} starts from an empty configuration and reaches a final
model containing every injected resonance without human intervention.
A controlled comparison, in which the knowledge-base guidance and memory are removed together, illustrates how the guidance can help prevent
physically incorrect assignments that nevertheless fit the data, while the memory supports a systematic search.

Two directions of future development follow naturally. First, the PWA research process itself can be distilled into reusable research capability. As analyses accumulate, the knowledge base should pool cards and playbooks across projects which allowing the lessons learned from one analysis to inform the next. 
This development would require mechanisms
for merging entries across analyses and for retrieving relevant knowledge as the knowledge base grows.
Second, the search for a suitable partial-wave model could be accelerated
using dedicated optimization methods. For example, Bayesian optimization
over model structures or learned heuristics for ranking candidate waves could reduce the number of fits required. More broadly, PWA is a representative
multistep, evidence-driven task, and the approach developed in \texttt{Auto-PWA} may be applicable to other complex analyses in particle
physics.

\section*{Acknowledgments}
This work is supported in part by the National Key R\&D Program of China under
Contract No.~2025YFA1613900, the National Natural Science Foundation of China
(NSFC) under Contracts Nos.  12690080,  12690082, 12225509 and 12235017, and the Strategic Priority
Research Program of the Chinese Academy of Sciences under Grant No.~XDA0480600.

\section*{Program availability}
The \texttt{Auto-PWA} framework described in this paper is publicly available at
\url{https://github.com/BHXiang/auto-pwa}. The fitting engine \texttt{CTPWA} is
available at \url{https://github.com/BHXiang/ctpwa}.

\bibliographystyle{unsrtnat}
\bibliography{main}

\end{document}